\documentclass[11pt,a4paper]{article}
\usepackage[margin=27mm,top=25mm,bottom=26mm]{geometry}
\usepackage{amsmath,amssymb,amsthm}
\usepackage{microtype,booktabs,float}
\usepackage[authoryear,round]{natbib}
\usepackage[hidelinks]{hyperref}
\usepackage{bookmark}
\hypersetup{
  pdftitle={Optimal Consistency, Robustness, and Smoothness for Learning-Augmented Caching},
  pdfauthor={Daniel Skachkov, Denis Ponomaryov, Yuriy Dorn, Alexander Demin},
  pdfkeywords={learning-augmented algorithms, online caching, paging, competitive analysis}
}

\newtheorem{theorem}{Theorem}[section]
\newtheorem{lemma}[theorem]{Lemma}
\newcommand{\OPT}{\mathrm{OPT}}
\newcommand{\ALG}{\mathrm{ALG}}
\newcommand{\E}{\mathbb E}
\newcommand{\Rank}{\text{\normalfont\scshape RankOracle}}
\newcommand{\Blind}{\text{\normalfont\scshape BlindOracle}}
\newcommand{\Eq}{\text{\normalfont\scshape Equitable}}
\newcommand{\ind}{\mathbf{1}}

\floatstyle{ruled}
\newfloat{algorithm}{htbp}{loa}
\floatname{algorithm}{Algorithm}
\newcounter{algline}
\newenvironment{pseudocode}
  {\small\begin{list}{\arabic{algline}:}{%
    \usecounter{algline}%
    \setlength{\leftmargin}{2.6em}%
    \setlength{\labelwidth}{2em}%
    \setlength{\labelsep}{0.6em}%
    \setlength{\itemsep}{0pt}%
    \setlength{\parsep}{0pt}%
    \setlength{\topsep}{3pt}}}
  {\end{list}}
\newcommand{\algstep}[1][0]{\item\hspace*{#1em}}

\title{\bfseries Optimal Consistency, Robustness, and Smoothness\\for Learning-Augmented Caching}
\author{\normalsize Daniel Skachkov$^{1,2}$ \quad Denis Ponomaryov$^{3}$ \quad Yuriy Dorn$^{1,2}$ \quad Alexander Demin$^{3}$\\[5pt]
  \small $^1$Institute for Artificial Intelligence, Lomonosov Moscow State University, Moscow, Russia\\
  \small $^2$Moscow Institute of Physics and Technology, Moscow, Russia\\
  \small $^3$Ershov Institute of Informatics Systems, Novosibirsk, Russia}
\date{}

\begin{document}
\maketitle

\begin{abstract}
Learning-augmented caching algorithms use predictions of future requests to reduce cache misses, but must also perform well when those predictions are inaccurate. We give a randomized algorithm with optimal consistency and robustness, and asymptotically optimal smoothness. Precisely, it is optimal under perfect predictions and has competitive ratio $H_k=\sum_{j=1}^k 1/j$ for a cache of size $k$, even under arbitrarily inaccurate predictions. If $\varepsilon=\eta/\OPT$ is the total absolute prediction error normalized by the offline optimum, its competitive ratio is
\[
1+O\!\left(\min\left\{\varepsilon,\,1+\ln\left(1+\frac{\varepsilon}{k}\right),\,\ln k\right\}\right).
\]
A matching lower bound shows that the excess over one is optimal up to universal constant factors, even if the algorithm knows the exact prediction error in advance and the predictions never overestimate the true values.
\end{abstract}

\section{Introduction}\label{sec:intro}

An online caching algorithm stores at most $k$ pages while serving a sequence of requests. A request to a page outside the cache causes a miss: the algorithm must load that page and, if necessary, evict another one. The difficulty is deciding which cached page will be needed least urgently. With knowledge of the future, Belady's algorithm answers this question optimally by evicting the page whose next request is farthest away \citep{Belady}.

Learning-augmented caching makes part of this future information available through predictions. In the model introduced by \citet{LV}, each request comes with a prediction of the next request to the same page.

Three guarantees characterize the performance of learning-augmented caching algorithms \citep{Succinct,Chen}: \emph{consistency} measures performance with perfect predictions, \emph{robustness} bounds performance with arbitrary predictions, and \emph{smoothness} describes the dependence on prediction error. We ask whether a single randomized algorithm can achieve optimal consistency and robustness while attaining the best possible dependence on prediction error.

\subsection{Model and Notation}

We use the notation of \citet{Wei}. The request sequence is $\sigma=(\sigma_1,\ldots,\sigma_n)$, and $h=(h_1,\ldots,h_n)$ is the prediction sequence, where $n\ge1$. At time $i$, the algorithm receives $(\sigma_i,h_i)$. The value $h_i\in\mathbb R$ predicts the next request time $y_i$ of page $\sigma_i$. By convention, $y_i=n+1$ if that page is not requested again. Define
\[
 e_i=|h_i-y_i|,\qquad
 \eta(\sigma,h)=\sum_{i=1}^n e_i.
\]
The input $(\sigma,h)$ is fixed independently of the algorithm's random choices.

A page is \emph{resident} in a cache if it is currently stored there. A request to a resident page is a \emph{hit}. Any other request is a \emph{miss}. We use the standard paging model: only the requested page is loaded on a miss, and a resident page is evicted only to make room on a miss when the cache is full. All caches start empty. We write $\ALG_A(\sigma,h)$ for the number of misses incurred by algorithm $A$ and $\OPT(\sigma)$ for the minimum offline cost. Both costs include the initial fill. We omit arguments when they are clear and set $\varepsilon=\eta/\OPT$. An algorithm is $c$-competitive if $\E\,\ALG_A\le c\,\OPT$ on every input. It is $1$-consistent if this holds with $c=1$ whenever $\eta=0$.

Write $\ALG_I(t)$ for the cumulative cost of policy $I$ through request $t$, with $\ALG_I(0)=0$. For a function $F$ of the number of processed requests, write $\Delta F(t)=F(t)-F(t-1)$. Thus $\Delta\ALG_I(t)$ is the miss indicator of policy $I$ on request $t$. We use $\ind_{\mathcal E}$ for the indicator of an event $\mathcal E$.

As in Wei's analysis, a cached page is represented by its most recent request index. We identify a resident page $v$ with this index when writing $h_v$ or $y_v$. A hit replaces the old index by $t$ and updates its prediction, without changing the resident pages. We use page names when discussing cache contents and request indices when comparing predictions.

\subsection{Prior Work}

Without predictions, the optimal randomized competitive ratio is $H_k=\sum_{j=1}^k 1/j$ \citep{Fiat,MS,ACN}. It is also a lower bound on robustness, since the predictions need not provide useful information. \citet{Chen} obtained a $1$-consistent algorithm, RPB-OM, with robustness $H_k+O(1)$ and suggested that achieving exact $H_k$-robustness would require ignoring predictions altogether. We show that this is not the case. Our algorithm simultaneously achieves $1$-consistency and $H_k$-robustness, with no additive term in either guarantee, and improves the dependence on prediction error, as summarized in Table~\ref{tab:comparison}.

\begin{table}[htbp]
\caption{Guarantees for RPB-OM \citep[Corollary~5.3 and Theorems~5.7--5.8]{Chen} and our algorithm (Theorem~\ref{thm:main}). The smoothness bounds are stated for $\varepsilon\ge1$.}
\label{tab:comparison}
\medskip
\centering
\begin{tabular*}{\columnwidth}{@{\extracolsep{\fill}}lcc@{}}
\toprule
Guarantee & RPB-OM & This work\\
\midrule
Consistency & $1$ & $1$\\
Robustness & $H_k+O(1)$ & $H_k$\\
Smoothness & $O(1+\ln(1+\varepsilon))$ & $O(1+\ln(1+\varepsilon/k))$\\
\bottomrule
\end{tabular*}
\end{table}

The scale $\eta/(k\OPT)$ already appears in the analysis of \Blind{} by \citet{Wei}, who proved that its competitive ratio is constant when $\varepsilon=O(k)$. For larger errors, \citet{Rohatgi} established a randomized lower bound of $\Omega(\ln\min\{\varepsilon/(k\ln k),k\})$. \citet[][Appendix~L]{Guard} asked whether a smoothness bound approaching this lower bound could be obtained together with $1$-consistency and bounded robustness. Related work studies restricted access to the predictor \citep{Im} and predictions consisting of one bit per request \citep{Succinct}.

\subsection{Main Results}

Our upper bound combines exact consistency and robustness with a logarithmic dependence on $\varepsilon/k$.

\begin{theorem}\label{thm:main}
For every $k\ge2$, there is a randomized algorithm for learning-augmented online caching that is $1$-consistent and $H_k$-robust. On every input, its competitive ratio is at most
\begin{equation}\label{eq:profile}
 1+O\!\left(\min\left\{\varepsilon,\,1+\ln\left(1+\frac{\varepsilon}{k}\right),\,\ln k\right\}\right),
\end{equation}
where $\varepsilon=\eta/\OPT$. The algorithm does not require advance knowledge of $n$, $\eta$, or $\OPT$.
\end{theorem}

The next theorem shows that the excess over one in~\eqref{eq:profile} is optimal up to constant factors. The lower bound applies to all randomized algorithms, without imposing consistency or robustness requirements.

\begin{theorem}\label{thm:lower}
For every $k\ge2$, the competitive ratio bound for any randomized learning-augmented online caching algorithm must be at least
\[
 1+\Omega\!\left(\min\left\{
 \varepsilon,\,1+\ln\left(1+\frac{\varepsilon}{k}\right),\,\ln k
 \right\}\right),
\]
where $\varepsilon=\eta/\OPT$. The lower bound holds at every value of $\varepsilon$, even if the algorithm knows $n$, $\eta$, and $\OPT$ in advance and all predictions satisfy $h_i\le y_i$.
\end{theorem}

The constants in both theorems are universal. Section~\ref{sec:powers} extends the results to power losses.

\subsection{Technical Overview}

The predictive cache alternates between two eviction rules. The corrector modifies \Blind{} by first checking for a resident page whose predicted return has passed. A matching potential bounds its excess cost by the number of predictions with error at least $1/2$.

The second rule, \Rank{}, handles larger errors. It samples victims by predicted rank, from overdue pages, or uniformly. We track successive evictions along chains. Suitable draws halve the remaining sampling weight, yielding a logarithmic bound in the number of errors of size at least $k/2$. Switching between the rules according to observed excess over the prefix optimum preserves both bounds without knowing either error count.

For exact robustness, we combine this predictive cache with \Eq{}. The switch also compares excess costs: it preserves zero excess under perfect predictions and adds only a fixed cost relative to \Eq{}. The slack supplied by the initial fill pays for this cost; a sharper argument handles $k=2$.

For the lower bound, we reveal a random permutation in batches and replay the pages already revealed. The replays prevent free evictions of known pages. Batches that roughly halve the number of unseen pages keep prediction error to $O(k^2)$ per round while forcing a harmonic number of expected misses. A two-pass version handles small errors.

\section{Learning-Augmented Algorithm}\label{sec:rules}

Since actual next request times are integers, our algorithm rounds each prediction to the nearest integer, breaking ties in favor of the smaller integer. In the description and analysis of this algorithm, $h_i$ denotes the rounded value. The errors $e_i$ and their sum $\eta$ always refer to the original predictions.

Our algorithm $A$ simulates a predictive algorithm $J$ and the classical randomized algorithm \Eq{} \citep[Section~4]{ACN}, denoted by $E$. The algorithm $J$ in turn simulates \Rank{}, defined in Section~\ref{sec:rank}. All simulations process every request, whether or not they are currently followed. Their random choices are independent of the random threshold used by $A$.

We use the standard procedure for \emph{following} a simulated policy \citep{Wei}. First update the target cache on request $\sigma_t$. If the follower misses and its cache is full, evict any resident page absent from the updated target cache, then load $\sigma_t$. Such a victim exists because the two caches have the same size and the target already contains $\sigma_t$. On a hit, only the request index and prediction are updated. Unless otherwise specified, ties are broken by a fixed deterministic rule.

While a target is fixed, a follower-only miss reduces the number of target pages absent from the follower's cache. A joint miss does not increase this number, and a target-only miss increases it by at most one. Hence, over any interval, the follower incurs at most the target's misses plus the initial discrepancy. This discrepancy is at most $k-1$, since both caches contain the preceding requested page. It is zero when both start empty.

\subsection{The Corrector and the Predictive Cache}\label{sec:predictive}

Consider the following eviction rule, which we call the \emph{corrector}. On a full-cache miss at time $t$, if some resident page $v$ has an \emph{overdue} prediction, meaning $h_v\le t$, evict one such page. Otherwise, evict a resident page with maximum prediction. The second case is the rule used by \Blind{}.

The predictive algorithm $J$ alternates between applying the corrector and following \Rank{}, a randomized algorithm described in Section~\ref{sec:rank}. To determine when to switch, $J$ tracks its excess cost over the offline optimum for each request prefix. Write
\[
 o_t=\OPT(\sigma_1,\ldots,\sigma_t),\qquad
 R_I(t)=\ALG_I(t)-o_t.
\]
Set $o_0=0$. We also maintain
\[
 M_J(t)=\max_{0\le u\le t} R_J(u).
\]
The excess $R_J$ can decrease, but its running maximum $M_J$ either stays unchanged or increases by one. The value $o_t$ can be computed by running Belady's algorithm on the prefix $(\sigma_1,\ldots,\sigma_t)$. Alternatively, it can be maintained incrementally using the work function representation of \citet[Section~2.2]{ACN}.

Algorithm $J$ starts with the corrector and switches between the two rules whenever $M_J$ has increased by another $2(k-1)$. Thus, $J$ applies the corrector to request $\sigma_t$ when $\lfloor M_J(t-1)/(2(k-1))\rfloor$ is even and follows \Rank{} when it is odd.

\subsection{RankOracle}\label{sec:rank}

The algorithm \Rank{} partitions the request sequence into the usual paging phases. Each phase is a maximal contiguous subsequence containing at most $k$ distinct pages. A request to a $(k+1)$st distinct page starts the next phase. Let $P_i$ denote the set of distinct pages requested during phase $i$, and let $V$ denote the cache maintained by \Rank{}.

The first phase requires no evictions. At the beginning of each subsequent phase $i$, keep the current cache $V$ and rank all pages of $P_{i-1}$ by decreasing last prediction, assigning rank one to the latest predicted return. Write $j(v)$ for the rank of page $v$ and keep these ranks fixed throughout the phase. Initialize $U=V\cap P_{i-1}$ and $L=\varnothing$. Before serving each request, remove the requested page from $U$ and $L$; remove every evicted page from both sets as well. Thus $U$ contains the pages retained from the preceding phase that have neither been requested nor evicted in the current phase. The set $L\subseteq U$ holds a group of overdue pages and is replenished only when empty, as specified below.

On a miss, first evict a page that was requested neither in the preceding phase nor so far in the current phase, if one is present in $V$. Otherwise, \Rank{} chooses uniformly among three eviction rules, as specified in Algorithm~\ref{alg:rank}. The first favors pages with late predicted returns, the second favors overdue pages, and the third ignores predictions entirely.

\begin{algorithm}[htbp]
\caption{Randomized eviction in \Rank{}}
\label{alg:rank}
\begin{pseudocode}
\algstep Draw $g$ uniformly from $\{1,2,3\}$, independently.
\algstep \textbf{if} $g=1$ \textbf{then}
  \algstep[1.5] Sample $v\in U$ with weights $j(v)^{-2}$.
\algstep \textbf{else if} $g=2$ \textbf{then}
  \algstep[1.5] \textbf{if} $L=\varnothing$ \textbf{then}
    \algstep[3] $L\gets\{v\in U:h_v<t-k/2\}$.
  \algstep[1.5] \textbf{end if}
  \algstep[1.5] Draw $v$ uniformly from $L$ if nonempty, and from $V$ otherwise.
\algstep \textbf{else}
  \algstep[1.5] Draw $v$ uniformly from $V$.
\algstep \textbf{end if}
\algstep Evict $v$, remove it from $U$ and $L$, and load $\sigma_t$.
\end{pseudocode}
\end{algorithm}

\subsection{The Randomized Switch}\label{sec:combine}

Our algorithm $A$ chooses between $J$ and $E$ by comparing their excess costs. A useful property of \Eq{} is that, after every request, its cache coincides with the final cache of some optimal schedule for the current prefix \citep[Section~4]{ACN}. Consequently, $E$ must incur a miss whenever $o_t$ increases. Hence the increments
\[
 a_t=\Delta M_J(t),\qquad
 b_t=\Delta R_E(t)=\Delta\ALG_E(t)-\Delta o_t
\]
both belong to $\{0,1\}$. These are the only costs used to update the switching rule.

Set
\[
q = 1-\frac{1}{5(k-1)}
\]
and $d_0=0$. Sample a threshold $\xi$ uniformly from $(0,1)$ once. After updating the simulations on request $t$, set
\begin{equation}\label{eq:counter}
 d_t=\max\{0,d_{t-1}+20a_t-b_t\}.
\end{equation}
Policy $A$ then follows $J$ if $\xi\le q^{d_t}$, and follows $E$ otherwise. Thus an increase in the predictive policy's maximum excess shifts probability toward $E$, while an increase in $E$'s excess shifts probability back toward $J$. The constants are chosen for the bounds in Lemma~\ref{lem:switch}.

Algorithm~\ref{alg:main} summarizes the update order.

\begin{algorithm}[htbp]
\caption{Learning-augmented caching policy $A$}
\label{alg:main}
\begin{pseudocode}
\algstep Start all caches empty and all counters at zero.
\algstep Set $r=k-1$, $q=1-1/(5r)$; draw $\xi\sim U(0,1)$.
\algstep \textbf{for} each request $(\sigma_t,h_t)$ \textbf{do}
  \algstep[1.5] Round $h_t$ and compute the prefix optimum $o_t$.
  \algstep[1.5] Update \Rank{} and $E$ on request $\sigma_t$.
  \algstep[1.5] \textbf{if} $\lfloor M_J(t-1)/(2r)\rfloor$ is even \textbf{then}
    \algstep[3] Serve $\sigma_t$ in $J$ using the corrector.
  \algstep[1.5] \textbf{else}
    \algstep[3] Serve $\sigma_t$ in $J$ by following \Rank{}.
  \algstep[1.5] \textbf{end if}
  \algstep[1.5] $M_J(t)\gets\max\{M_J(t-1),\ALG_J(t)-o_t\}$.
  \algstep[1.5] $R_E(t)\gets\ALG_E(t)-o_t$.
  \algstep[1.5] $d_t\gets\max\{0,d_{t-1}+20\Delta M_J(t)-\Delta R_E(t)\}$.
  \algstep[1.5] Serve $\sigma_t$ in $A$ by following $J$ if $\xi\le q^{d_t}$, and $E$ otherwise.
\algstep \textbf{end for}
\end{pseudocode}
\end{algorithm}

\section{Analysis of the Predictive Cache}\label{sec:analysis}

We analyze both rules of $J$ separately and then show why alternating between them preserves both bounds. The relevant error counts are
\[
 W=\#\{i:h_i\ne y_i\},\qquad N=\#\{i:e_i\ge k/2\}.
\]
These quantities are used only in the analysis. Our first goal is the pathwise bound
\begin{equation}\label{eq:two-modes}
 M_J(n)\le4\min\{W,\ALG_{\Rank}\}.
\end{equation}
We then bound $\E\,\ALG_{\Rank}$ in terms of $N$.

\subsection{The Corrector's Excess Cost}\label{sec:small}

Several analyses use inversions between predicted and actual return times \citep{Rohatgi,Wei,Emek}. We count evictions of pages with inaccurate predictions.

\begin{lemma}\label{lem:small}
Suppose $J$ uses the corrector throughout requests $\sigma_{s+1},\ldots,\sigma_f$, where $0\le s<f\le n$. Let $W(s,f)$ count the indices $i$ evicted by $J$ during this interval for which $h_i\ne y_i$. Then
\[
 R_J(f)-R_J(s)\le W(s,f)+(k-1)\ind_{\{s>0\}}.
\]
\end{lemma}

\begin{proof}
Fix an optimal schedule $O$ for the prefix through $f$. Its cost through $s$ is at least $o_s$, so its cost on $(s,f]$ is at most $o_f-o_s$. We compare $J$ with $O$ using a bipartite representation of their caches, as in \citet{Wei}.

\paragraph{The graph and its invariants.}
After each request $t$, form the complete bipartite graph whose left vertices are the request indices in $O$'s cache and whose right vertices are those in $J$'s cache. An index present in both caches has a separate copy on each side. Maintain a perfect matching with the following invariants: every vertex belongs to exactly one pair, and every common index $w$ is paired with itself. Initialize the matching at time $s$ by matching common indices to themselves and pairing the remaining vertices arbitrarily. For each pair $(w,z)$, with $w$ on the offline side, set
\[
 c(w,z)=\ind_{\{w\ne z,\,h_z>y_w\}},
\]
and let $\Phi(t)$ be the sum of these values after request $t$. Thus $\Phi$ counts nonidentity pairs in which $J$'s prediction is later than the offline page's true return. If $s=0$, the graph is empty and $\Phi(s)=0$. Otherwise, both caches contain $\sigma_s$, so $\Phi(s)\le k-1$. Before the first fill, the two caches agree and all pairs are identity pairs.

\paragraph{Updating the matching.}
Once the caches are full, each removes one request index at every step: the victim on a miss, or the previous index of the requested page on a hit. Suppose $O$ removes $u$ and $J$ removes $v$. If they are paired, delete $(u,v)$. Otherwise, replace their two pairs by
\[
 (u,z),\ (w,v)\ \longrightarrow\ (w,z).
\]
Then insert the two copies of the new index $t$ and pair them. This preserves both invariants: the surviving vertices remain matched, and every surviving common index keeps its identity pair. The new pair $(t,t)$ contributes zero to $\Phi$.

We show that $\Delta\ALG_J(t)+\Delta\Phi(t)$ is at most $\Delta\ALG_O(t)$, with one additional unit allowed if $J$ evicts an index counted in $W(s,f)$. A joint hit replaces an identity pair and leaves $\Phi$ unchanged. If only $O$ misses, at most one new pair contributes, so $\Delta\Phi\le1$. It remains to consider misses of $J$, with victim $v$.

\paragraph{The victim satisfies \boldmath$h_v>t$.}
The corrector then found no overdue page, so all resident predictions exceed $t$ and $h_v$ is maximal. In a two-pair update, $h_z\le h_v$ implies $c(w,z)\le c(w,v)$ unless $w=v$. In that exceptional case, the removed pair $(v,v)$ contributes zero, and a positive new contribution requires $h_z>y_v$, hence $h_v>y_v$. This eviction is therefore counted in $W(s,f)$. On a joint miss, this proves the required bound. If $O$ hits, its removed index $u$ is absent from $J$ and has $y_u=t$. Its pair contributes one because all predictions in $J$ exceed $t$. Deleting that pair pays for $J$'s miss, including when $(u,v)$ is itself a pair.

\paragraph{The victim satisfies \boldmath$h_v\le t$.}
Since $v$ is not the requested page, $y_v\ge t+1$. Thus this eviction is counted in $W(s,f)$. On a joint miss, $\Delta\Phi\le1$ suffices. If $O$ hits and the removed indices belong to different pairs, then $y_u=t<y_w$ and $u\ne z$, so $c(w,z)\le c(u,z)$. Hence the potential does not increase. If they belong to the same pair, deleting it also cannot increase the potential. The additional unit covers $J$'s miss in either case.

Summing the one-step bounds gives
\[
 \ALG_J(f)-\ALG_J(s)+\Phi(f)-\Phi(s)
 \le o_f-o_s+W(s,f).
\]
The initial potential bound and $\Phi(f)\ge0$ prove the lemma.
\end{proof}

\subsection{Combining the Two Predictive Bounds}\label{sec:modes}

Call a maximal interval using one rule a \emph{block}. It is complete when $M_J$ has risen by $2(k-1)$ since its start. At the final request $f$ of a complete block $(s,f]$, the excess attains its running maximum. Hence
\[
 R_J(f)-R_J(s)\ge M_J(f)-M_J(s)=2(k-1).
\]
By Lemma~\ref{lem:small}, each complete corrector block evicts at least $k-1$ indices counted in $W$. For the first block, if complete, this bound improves to $2(k-1)$ since $s=0$. Each request index can be evicted only once, so these charges are distinct across blocks. Each complete \Rank{} block incurs at least $2(k-1)$ misses in $J$. By the follower bound in Section~\ref{sec:rules}, the simulation of \Rank{} incurs at least $k-1$ misses on that block.

If the cache never fills, $M_J(n)=0$. Otherwise, let $m$ be the number of completed pairs of blocks, each consisting of a corrector block followed by a \Rank{} block. Then
\[
 M_J(n)<4(k-1)(m+1).
\]
Since the initial fill occurs entirely within the first corrector block and each complete \Rank{} block incurs at least $k-1$ misses in \Rank{}, we have
\[
 \ALG_{\Rank}\ge k+m(k-1).
\]
If the first block is complete, there are at least $m$ complete corrector blocks, each accounting for at least $k-1$ distinct indices counted in $W$, with the first block accounting for an additional $k-1$. Hence
\[
 W\ge(m+1)(k-1).
\]
Otherwise, $J$ uses the corrector throughout the entire sequence. Applying Lemma~\ref{lem:small} to a prefix attaining $M_J(n)$ gives $M_J(n)\le W$. These estimates prove~\eqref{eq:two-modes}.

\subsection{The Logarithmic Error Bound}\label{sec:rankproof}

\begin{lemma}\label{lem:rank}
For an absolute constant $C$,
\[
 \E \ALG_{\Rank} \le C\bigl(1+\ln(1+N/\OPT)\bigr)\OPT.
\]
\end{lemma}

\begin{proof}
Fix a phase after the first and condition on the cache $V$ at its start. Let $O$ be the set of pages requested in the preceding phase, and let $P$ be the set requested in the current phase. Thus $|O|=k$. If the last phase has fewer than $k$ distinct pages, pad $P$ with pages of $O\setminus P$ until $|P|=k$. Let $D$ be the number of pages of $O$ missing from $V$ at phase start plus $|P\setminus O|$. For each page in $O$, consider the prediction issued at its last request in the preceding phase. Let $B$ be the number of these predictions whose error before rounding is at least $k/2$. We bound the conditional expected number of misses of \Rank{} in this phase by
\begin{equation}\label{eq:phase}
 O\bigl(D(1+\ln(1+B/D))\bigr).
\end{equation}

\paragraph{The cache carried into the phase.}
Before the first randomized eviction, every evicted page lies outside $O$ and has not yet been requested in the current phase. A page already requested in the phase therefore remains resident throughout this initial segment. Each miss is either the first request to a new page or the first request to a page of $O$ absent at phase start. There are at most $D$ such misses. If no randomized eviction occurs, this proves the phase bound.

Just before the first randomized eviction, all residents belong to $O$ or have already been requested in the current phase. Hence $V\subseteq O\cup P$, and this inclusion persists. From this point on, all evictions use the three sampling branches. Call the pages of $O\setminus P$ \emph{unused}. Since $|V|=|P|=k$, the number $S$ of unused residents equals the number of pages of $P$ absent from $V$. It is at most $|O\setminus P|=|P\setminus O|\le D$ and cannot increase. Before a miss it is positive, and every unused resident belongs to $U$. In particular, the rank branch always has a nonempty sampling set.

\paragraph{One chain per missing page.}
At the first randomized eviction, start one chain at each missing page of $P$. There are at most $|P\setminus O|$ chains. If a miss at $x$ evicts a page of $P$, append that victim to the chain ending at $x$. If the victim is unused, terminate the chain. The active chains end at exactly the $S$ missing pages of $P$. A chain can incur another miss only when its current endpoint is requested. We now bound the randomized evictions by measuring progress between successive misses on each chain.

\paragraph{Counting successful draws.}
Before each randomized eviction at time $t$, consider the three ranges
\[
 (t+k/2,\infty),\quad(-\infty,t-k/2),\quad[t-k/2,t+k/2].
\]
Associate the ranges with the rank, overdue, and uniform branches, respectively. Designate the first branch whose range contains the predictions of at least $\lceil S/3\rceil$ unused residents. We call a draw a \emph{success} if it chooses the designated branch and passes the test defined below. The tests are used only in the proof and may depend on future requests. For every fixed input and history before the draw, the relevant test accepts with conditional probability at least $1/2$ once its branch is chosen. A randomized eviction therefore succeeds with probability at least $1/6$. Summing conditional expectations over these evictions gives
\[
 \E[\text{randomized evictions in the phase}]
 \le 6\,\E[\text{successes in the phase}].
\]

\paragraph{A common test for the first two branches.}
Both branches use the following weighted-median test. Consider a set that only loses pages and from which pages are sampled with fixed positive weights. Order the set by next request time within the phase, placing pages that do not return last. Accept a victim if the cumulative weight up to and including it is at least half the total. The rejected pages have less than half the total weight, so acceptance has probability at least $1/2$. Before the next miss on the same chain, the victim and all earlier pages in this order have left the set. A success thus reduces the weight by at least a factor of two before that chain continues, unless the set is refilled.

\paragraph{Rank draws.}
Let $T=\sum_{v\in U}j(v)^{-2}$ be the total rank weight. We handle large and small values of $T$ separately. While $T\ge2/D$, accept every victim of rank at most $D$. The tail bound $\sum_{j>D}j^{-2}\le1/D$ implies that these ranks carry at least half the available weight. There can be at most $D$ successes of this type, because each rank leaves $U$ at most once.

When $T<2/D$, apply the weighted-median test. To bound the number of halvings, we need a lower bound on $T$ whenever the rank branch is designated. Its first $a=\lceil S/3\rceil$ available ranks then have predictions above $t+k/2$. A smaller unavailable rank was either absent at phase start, requested in this phase, or evicted without yet returning. In the second case, its phase-start prediction exceeds its true return by enough to give original error at least $k/2$, so at most $B$ ranks fall into this case. In the third case, each chain accounts for at most one such victim, including its terminal victim. The initially absent old pages and the chains together number at most $D$. Thus the $a$th available rank is at most $B+D+a\le B+2D$, giving
\[
 \frac{S}{3(B+2D)^2}\le T<\frac{2}{D}.
\]
Assign labels $1,2,\ldots$ in reverse order of termination, giving the smallest labels to chains still active at phase end, in any order. The largest label is at most $D$. While chain $i$ is active, at least $i$ chains remain, so $S\ge i$. Combining the upper and lower bounds on $T$ with the halving property bounds the number of successes on that chain with $T<2/D$ by
\[
 1+\log_2\frac{6(B+2D)^2}{Di}.
\]
The logarithm splits into $\log_2 6+2\log_2(2+B/D)+\log_2(D/i)$. Since $\sum_{i=1}^D\ln(D/i)\le\int_0^D\ln(D/x)\,dx=D$, summing over chains gives~\eqref{eq:phase} for rank successes.

\paragraph{Overdue draws.}
When the overdue branch is designated, $L$ is nonempty after any necessary refill. We analyze each group $j$ formed by a refill that eventually yields a success. Let $m_j$ be its initial size and $S_j$ the number of active chains at its first success. Within the group, apply the weighted-median test with unit weights. While $|L|\ge S_j$, the halving property allows at most $1+\max\{0,\log_2(m_j/S_j)\}$ successes on each of the $S_j$ active chains. Once $|L|<S_j$, fewer than $S_j$ further draws can be made from that group.

Every page admitted to a group has original error greater than $k/2$ and leaves $U$ before the next refill. Thus $\sum_j m_j\le B$. To bound $\sum_j S_j$, observe that at the first success of group $j$, at least $S_j/3$ unused residents have predictions below the current time minus $k/2$. Any of these pages still present at the next refill joins that group and must be evicted before a further refill, since it is never requested. Each unused page can therefore be counted at most twice. It follows that $\sum_j S_j\le6D$, and concavity gives
\[
 \sum_j S_j\ln(1+m_j/S_j)\le6D\ln(1+B/(6D)).
\]
Here we used that $x\ln(1+b/x)$ is nondecreasing in $x>0$ for $b\ge0$. This gives~\eqref{eq:phase} for overdue successes.

\paragraph{Uniform draws.}
Partition the phase into windows of $\lceil k/2\rceil$ requests, truncating the last window if necessary. Accept a uniformly sampled victim if it is not requested again in the current window. Fewer than $k/2$ requests remain in the window, so the test accepts with probability at least $1/2$. For a window $j$ containing a uniform success, let $S_j$ be the number of active chains at the first such success. A successful chain cannot continue within that window. There are therefore at most $S_j$ uniform successes in it.

At that first success at least $S_j/3$ unused residents have predictions within $k/2$ of the current time. A fixed prediction meets this condition for at most $k+1$ consecutive steps, intersecting at most three windows. Thus $\sum_j S_j\le9D$.

\paragraph{Summing over phases.}
The three success counts bound the expected number of randomized evictions by~\eqref{eq:phase}. Adding at most $D$ initial misses preserves that bound. At the end of a complete phase, at most $|P\setminus O|$ phase pages are missing: after randomized evictions begin this follows from $S\le|P\setminus O|$, and if none occur every requested page remains resident.

If a phase contains $d$ pages absent from the preceding phase, their union contains $k+d$ distinct pages and forces at least $d$ offline misses. Each request belongs to at most two such pairs. Hence the total number of new pages over phases after the first is at most $2\OPT$. The preceding paragraph bounds the total number of old pages missing at phase starts by the same quantity. Therefore $\sum D\le4\OPT$. Each prediction counted in $B$ was issued in the preceding phase and is counted only once, giving $\sum B\le N$. Concavity yields
\[
 \sum D\ln(1+B/D)\le4\OPT\ln(1+N/(4\OPT)).
\]
These bounds on the sums hold for every realization of the caches. The first phase costs at most $\OPT$. Taking expectations over the starting caches and summing the phase bounds gives
\[
 \E\,\ALG_{\Rank}\le O\bigl(1+\ln(1+N/\OPT)\bigr)\OPT.
\]
\end{proof}

\section{Robustness and Smoothness}\label{sec:robust}

A standard combiner competes with the better of two caching policies, but loses a multiplicative factor. The deterministic guarantee has factor two \citep{Fiat}. The randomized guarantee has factor $1+\gamma$ and an additive cost of $O(k/\gamma)$ for $0<\gamma<1/4$ \citep{BB,Wei}. Applying either guarantee directly would lose exact consistency or exact $H_k$-robustness. We instead compare the policies through their excess over the prefix optimum.

\subsection{The Cost of Switching}

The switch in Section~\ref{sec:combine} is based on a two-state strategy for metrical task systems \citep{BBBT,Seiden}. It treats the two targets differently: relative to $J$, it allows a constant factor on the excess; relative to $E$, it allows only an additive cost. The first comparison preserves zero excess under perfect predictions. The second can be combined with the slack in the robustness bound for $E$. Section~\ref{sec:mts} explains the connection to the two-state strategy.

\begin{lemma}\label{lem:switch}
The switch in Algorithm~\ref{alg:main} satisfies
\begin{align*}
 \E\,\ALG_A&\le\OPT+20\,\E M_J(n),\\
 \E\,\ALG_A&\le\E\,\ALG_E+5(k-1)/4.
\end{align*}
For $k=2$ the second bound improves to $\E\,\ALG_E+1$.
\end{lemma}

\begin{proof}
Fix the input. We first express the cost of following the two simulated policies in terms of their excesses and the number of target changes. We then average over the random threshold and prove both comparisons with the same potential.

\paragraph{Accounting for changes of target.}
We first bound the gap between the current excess of $J$ and its running maximum. Consider a schedule that serves the first $u$ requests optimally and then follows $J$ through time $v\ge u$. The follower bound from Section~\ref{sec:rules} gives
\[
 o_v\le o_u+(k-1)+\ALG_J(v)-\ALG_J(u).
\]
Rearranging and maximizing over $u\le v$ yields $0\le M_J(v)-R_J(v)\le k-1$. Consequently, on a maximal interval $(u,v]$ during which $A$ follows $J$, its cost above $o_v-o_u$ is at most
\[
 (k-1)+R_J(v)-R_J(u)\le 2(k-1)+M_J(v)-M_J(u).
\]
The corresponding bound for an interval following $E$ is $(k-1)+R_E(v)-R_E(u)$. The initial interval has no entry cost, because both caches start empty. It is therefore enough to charge $2(k-1)$ whenever the target changes to $J$, $(k-1)$ whenever it changes to $E$, and $a_t$ or $b_t$ for serving request $t$, according to the chosen target. The sum of these charges bounds $\ALG_A-\OPT$.

\paragraph{One potential for both comparisons.}
Condition on the complete simulated runs of $J$ and $E$. Their randomness is independent of $\xi$, so the threshold remains uniform. For one request, abbreviate $a=a_t$, $b=b_t$, $d=d_{t-1}$, $d'=d_t$, $p=q^d$, and $p'=q^{d'}$. A change of target occurs exactly when $\xi$ lies between $p$ and $p'$, apart from endpoints of probability zero. Writing $x_+=\max\{x,0\}$, the expected charge is
\[
 w_t=p'a+(1-p')b+(k-1)(p-p')_++2(k-1)(p'-p)_+.
\]
We do not condition on earlier target choices, since they depend on the same threshold. Set $K=5(k-1)/4$ and use the potential $Kp$. We claim that
\begin{equation}\label{eq:step}
 w_t+K(p'-p)\le\min\{b,\ 20a+d-d'\}.
\end{equation}
There are only four possible pairs $(a,b)$. If $(a,b)=(1,0)$, Bernoulli's inequality gives $p-p'=p'(q^{-20}-1)\ge4p'/(k-1)$. The left-hand side is then $p'-(K-(k-1))(p-p')\le0$. If $a=b=1$, the update is $d'=d+19$, and the left-hand side is $1-(K-(k-1))(p-p')\le1$. If $(a,b)=(0,1)$ and $d>0$, use $p'=5(k-1)(p'-p)$ and $2(k-1)+K\le5(k-1)$ to bound the left-hand side by one. In the remaining cases, both sides of~\eqref{eq:step} are zero.

Each expression on the right of~\eqref{eq:step} gives a separate bound. Summing from $d_0=0$ and telescoping the potential gives
\[
 \E_\xi[\ALG_A-\OPT]\le\min\{R_E(n),\,20M_J(n)-d_n\}+K(1-q^{d_n}).
\]
For the comparison with $E$, bound $K(1-q^{d_n})$ by $K$. For the comparison with $J$, use $K(1-q^{d_n})\le Kd_n/(5(k-1))\le d_n$, which cancels the negative term $-d_n$. Averaging over the simulated runs proves the first two bounds of the lemma.

\paragraph{The first return for $k=2$.}
For $k=2$, we need to reduce the additive bound from $5/4$ to one. Let $t$ be the first request after the appearance of the third distinct page for which $\sigma_t$ has appeared before and $\sigma_t\ne\sigma_{t-1}$. Before this time, every policy pays once per distinct page. Hence $d_{t-1}=0$ and $A$ has followed $J$ from the start. If no such time exists, all costs coincide.

Otherwise, the feasible cache pairs just before $t$ consist of the latest page and any one of the other distinct pages seen so far. Each such pair can be obtained by retaining its other page from that page's first request. By symmetry of the sampling rule of \Eq{}, this other page is uniform among at least two candidates. Therefore $E$ misses at $t$ with probability at least $1/2$.

On this miss, $b=1$ because $\Delta o_t=0$. If $a=0$, the left-hand side of~\eqref{eq:step} is zero, saving one relative to the charge $b$. If $a=1$, both $J$ and $A$ also miss. Every optimal schedule for the prefix through $t$ hits on request $t$, so the updated cache of $E$ is exactly $\{\sigma_{t-1},\sigma_t\}$. If $A$ switches to $E$, it retains $\sigma_{t-1}$ and loads $\sigma_t$, acquiring the same pair. The entry charge of one is unnecessary on this switch, since both policies miss and their updated caches agree. The switch has probability $1-q^{19}$. The expected saving is thus at least $(1-q^{19})/2>1/4$, which reduces the additive cost to at most one.
\end{proof}

\subsection{Proof of Theorem~\ref{thm:main}}

The predictive and switching bounds together give three estimates on the cost of $A$.

\begin{lemma}\label{lem:upper}
For every $k\ge2$,
\[
 \E\,\ALG_A\le\OPT+80\min\{W,\E\,\ALG_{\Rank}\}.
\]
\end{lemma}

\begin{proof}
By Lemma~\ref{lem:switch} and~\eqref{eq:two-modes},
\begin{align*}
 \E\,\ALG_A
 &\le\OPT+20\E\,M_J(n)\\
 &\le\OPT+80\E\min\{W,\ALG_{\Rank}\}\\
 &\le\OPT+80\min\{W,\E\,\ALG_{\Rank}\}.
\end{align*}
\end{proof}

\begin{proof}[Proof of Theorem~\ref{thm:main}]
Since each prediction that remains incorrect after rounding contributes at least $1/2$ to the total prediction error, we have $W\le2\eta$. By Lemma~\ref{lem:upper},
\[
 \E\,\ALG_A\le\OPT+160\eta.
\]
This proves $1$-consistency and yields the first term of~\eqref{eq:profile}. Combining Lemmas~\ref{lem:upper} and~\ref{lem:rank} and using $N\le2\eta/k$, we obtain
\[
 \frac{\E\,\ALG_A}{\OPT}\le1+O\!\left(1+\ln\left(1+\frac{\varepsilon}{k}\right)\right).
\]

It remains to prove $H_k$-robustness. If the cache never fills, all costs coincide. Otherwise, the nonnegative potential in \citet[Theorem~2]{ACN} is zero at the first fill. On each subsequent request, the expected cost of $E$ plus the expected change in potential is at most $H_k\Delta o_t$. Summing gives
\[
 \E\,\ALG_E\le k+H_k(\OPT-k).
\]
Thus, relative to $H_k\OPT$, the initial fill leaves a slack of $k(H_k-1)$. For $k\ge3$, we have
\[
 k(H_k-1)\ge\frac{k}{2}+k-2\ge\frac{5(k-1)}{4},
\]
where the first inequality follows from $1/j\ge1/k$ for $3\le j\le k$. This covers the additive term in Lemma~\ref{lem:switch}. When $k=2$, the slack is exactly one, and the sharper bound in Lemma~\ref{lem:switch} applies. In both cases,
\[
 \E\,\ALG_A\le H_k\OPT.
\]
Since $H_k-1\le\ln k$, this also yields the last term of~\eqref{eq:profile}.
\end{proof}

\subsection{Relation to Two-State Task Systems}\label{sec:mts}

The target probabilities in Section~\ref{sec:combine} arise as a limit of Strategy~2 of \citet[Section~4]{BBBT}. The direct proof of Lemma~\ref{lem:switch} does not require this correspondence.

Fix $L>20n$ and consider states $(E,J)$, with initial state $J$, offline distance one, service multipliers $(L,L/20)$, and online movement cost $19/(40\ln(1/q))$. For $z=20a_t-b_t$, assign offline service costs $\max\{-z,0\}/L$ at $E$ and $\max\{z,0\}/L$ at $J$. Let $w_I$ be the minimum offline cost of ending at state $I$, allowing a final move. A service charge $x$ at $I$ updates this value to $\min\{w_I+x,w_{I'}+1\}$, where $I'$ is the other state.

It follows that $L(1-w_E+w_J)$ starts at zero and obeys~\eqref{eq:counter}; the upper cap $2L$ is never reached. Substituting $w_E-w_J=1-d_t/L$ into their equation~(10) gives probability $(q^{d_t}-q^{2L})/(1-q^{2L})$ for state $J$. As $L\to\infty$, this probability tends to $q^{d_t}$, which is the rule used by our algorithm.

\section{Lower Bound}\label{sec:lower}

\subsection{A Common Input Distribution}\label{sec:construction}

We use the pages $1,\ldots,k+1$. Fix integers $\ell\ge1$, $2\le m\le k$, $0\le b\le\ell$, and
\[
 0\le a_1\le\cdots\le a_d=m-1,
 \qquad d\ge2.
\]
The sequence starts with the first $k(\ell-b+1)$ terms of the periodic sequence
\[
 1,2,\ldots,k+1,1,2,\ldots,k+1,\ldots.
\]
This prefix is followed by $b$ random rounds.

We guarantee the following invariant: at the start of a round, the preceding $k$ requests are distinct. This holds for the prefix. Let $z$ be the unique page absent from these requests. If the round starts at time $t$, set $p_i=\sigma_{t-i}$ for $1\le i\le k$. The pages $p_1,\ldots,p_m$ are the \emph{candidates}, and we write
\[
 F=(z,p_{m+1},\ldots,p_k).
\]

In each round, choose a uniform permutation $x_1,\ldots,x_m$ of the candidates, independently of the preceding choices. The round requests
\[
 p_2,\ldots,p_m,\quad
 (F,x_1,\ldots,x_{a_1}),\ldots,
 (F,x_1,\ldots,x_{a_d}).
\]
Each parenthesized list is a \emph{pass}, with $F$ expanded into its constituent requests. A pass with $a_j=0$ consists only of $F$. A candidate is \emph{revealed} when it first appears among the passes of the current round. The candidate $x_m$ appears in none of the passes and becomes $z$ in the next round.

The requests at times $t-1,t,\ldots,t+m-2$ are to $p_1,p_2,\ldots,p_m$, respectively. Give each of these $m$ requests a prediction equal to the time at which $x_1$ is revealed in this round. All remaining requests receive exact predictions.

Partition the prefix into $\ell-b+1$ blocks of $k$ requests. The first block forces $k$ misses. Each later block consists of all pages except the last page of the preceding block and therefore forces at least one miss. Belady attains these bounds. Its cost on the prefix is $k+\ell-b$.

The first $k$ requests of each round are $p_2,\ldots,p_m,F$. Since the immediately preceding request was to $p_1$, every policy holds $p_1$ at the start of the round. The next $k$ requests are to all other pages, so they force at least one miss. The offline policy can serve the entire round with one miss by evicting $x_m$ when loading $z$. Its cache then consists of exactly the pages in the final pass. Consequently,
\[
 \OPT=k+\ell.
\]
Every miss after the first $k$ requests of a round is additional to these compulsory misses.

For fixed parameters, all round lengths and positions at which candidates are revealed are fixed. The omitted candidate returns as the next round's $z$, at position $m$ of that round, or has next-request value $n+1$ in the final round. The sum of prediction errors in each round is therefore fixed. Thus $n$, $\eta$, and $\OPT$ are constant on the support, and every prediction satisfies $h_i\le y_i$. Before each reveal, the predictions seen so far depend only on the fixed parameters, the preceding rounds, and the order of the candidates already revealed in this round.

\subsection{The Small-Error Bound}\label{sec:hide}

\begin{lemma}\label{lem:hide}
For integers $2\le m\le k$ and $1\le b\le\ell$, there is an input distribution with
\[
 \OPT=k+\ell,\qquad
 \eta=b\binom{m}{2}+(b-1)(m-1),
\]
on which every deterministic online algorithm has expected cost at least
\[
 k+\ell+b(1-1/m).
\]
\end{lemma}

\begin{proof}
Use the construction from Section~\ref{sec:construction} with two passes and $(a_1,a_2)=(0,m-1)$. Each round is
\[
 p_2,\ldots,p_m,\quad F,\quad (F,x_1,\ldots,x_{m-1}),
\]
and has $2k$ requests. The common prediction is the position of $x_1$.

At the end of the first pass, some page is absent from the online cache. If it is a noncandidate, it returns in the second pass. If it is a candidate, it returns in that pass with probability $1-1/m$. Thus the expected additional cost is at least $1-1/m$. Summing over the $b$ rounds proves the cost bound.

For each $1\le j\le m-1$, the prediction for $x_j$ issued before the first pass has error $j-1$. The prediction for $x_m$ has error $m-1$ in the final round and $2m-2$ in every preceding round, since in the latter case $x_m$ returns as $z$ after the first $m-1$ requests of the next round. Therefore,
\[
 \eta
 =b\sum_{j=0}^{m-1}j+(b-1)(m-1)
 =b\binom{m}{2}+(b-1)(m-1).
\]
\end{proof}

\subsection{The Logarithmic Bound}

\begin{lemma}\label{lem:batches}
For integers $2\le m\le k$ and $\ell\ge1$, there is an input distribution with
\[
 \OPT=k+\ell,\qquad
 \eta\le\ell\left(\binom{m}{2}+(k+1)(m-1)\right),
\]
on which every deterministic online algorithm has expected cost at least $k+\ell H_m$.
\end{lemma}

\begin{proof}
Use the same construction with $b=\ell$. Starting from $a_0=0$, set
\[
 a_j=m-\left\lfloor\frac{m-a_{j-1}}2\right\rfloor
\]
until $a_{d-1}=m-1$. Then set $a_d$ to $m-1$ as well. Every pass except the last reveals new candidates, and the last pass repeats the preceding one.

\paragraph{Expected cost.}
Consider a pass reducing the number of unrevealed candidates from $r$ to $u=\lfloor r/2\rfloor$. Associate with it the interval from its first newly revealed candidate through the first $k+1-u$ requests of the next pass. Those requests repeat $F$ and all $m-u$ candidates revealed so far. These intervals are disjoint and cover all requests after the first occurrence of $F$ in the round.

Suppose $j$ candidates remain unrevealed after a prefix of the new candidate requests in this pass. Conditional on any observed history, the expected remaining cost through the end of this interval is at least $H_j-H_u$. We prove this by induction from $j=u$ up to $j=r$. For $j=u$, the bound is zero.

For $j>u$, suppose first that an absent page is a noncandidate or a candidate revealed earlier in this round. It must return before the interval ends and force a miss. This suffices because
\[
 H_j-H_u\le H_r-H_u\le\frac{r-u}{u+1}\le1.
\]
Otherwise, all noncandidates and previously revealed candidates are resident. One unrevealed candidate is absent. The next request is uniform among the $j$ unrevealed candidates, so its miss probability is at least $1/j$. Applying the induction hypothesis after this request gives expected remaining cost at least
\[
 \frac1j+H_{j-1}-H_u=H_j-H_u.
\]
Summing over the intervals gives expected cost at least $H_m-1$ after the first $k$ requests of the round. Including the compulsory miss among those requests yields
\[
 \E\,\ALG_A\ge k+\ell H_m.
\]

\paragraph{Prediction error.}
If we kept only the first appearances of candidates in the passes, their offsets from the common prediction would be $0,\ldots,m-2$. Assign the omitted candidate the next offset $m-1$ for this calculation, giving total baseline error $\binom{m}{2}$. After a pass leaves $u$ candidates unrevealed, the next pass begins with $k+1-u\le k$ repeated requests. These delay each of the $u$ remaining candidates by at most $k$. The successive values of $u$ sum to at most $m-1$, so these delays contribute at most $k(m-1)$ in total. The omitted candidate also waits through the next round's initial $m-1$ candidate requests before returning as $z$, adding $m-1$. In the final round, its next-request value is $n+1$, which only decreases its error. Therefore,
\[
 \eta\le\ell\left(\binom{m}{2}+(k+1)(m-1)\right).
\]
\end{proof}

\subsection{Proof of Theorem~\ref{thm:lower}}

Fix a randomized online algorithm $A$ and let $\ell\ge k$. In either distribution, set $h_n=n+1-\delta$ on every input for a fixed $\delta\ge0$. This increases $\eta$ by $\delta$. Since $n$, $\eta$, and $\OPT$ remain constant on the support, they reveal nothing about the permutations. The last prediction cannot affect whether the last request is a miss. Thus the corresponding bound still holds for every deterministic algorithm given these values. By Yao's principle, it holds in expectation for $A$ on some fixed input in the modified support.

Taking $m=2$ in Lemma~\ref{lem:hide} gives
\[
 \frac{\E\,\ALG_A}{\OPT}-1
 \ge\frac{b}{2(k+\ell)}
\]
for every $\varepsilon\ge(2b-1)/(k+\ell)$. Choosing the largest admissible $b\le\ell$ yields $\Omega(\min\{\varepsilon,1\})$ for every $\varepsilon\ge1/(k+\ell)$.

For $\varepsilon\ge4k$, take
\[
 m=\min\left\{k,\left\lfloor
 \frac{\varepsilon}{2k}\right\rfloor\right\}
\]
in Lemma~\ref{lem:batches}. Since $\binom{m}{2}+(k+1)(m-1)\le2km$, we obtain
\begin{equation}\label{eq:loglower}
 \frac{\E\,\ALG_A}{\OPT}-1
 \ge\frac{\ell(H_m-1)}{k+\ell}
 =\Omega(\ln m).
\end{equation}
Combining the two bounds and letting $\ell$ grow arbitrarily large proves the theorem.

\section{Sharp Bounds for the Optimal Ratio}\label{sec:limits}

Let $\rho_k(\varepsilon)$ be the infimum, over randomized online algorithms, of the worst-case expected ratio on inputs satisfying $\eta\le\varepsilon\OPT$. The algorithm may depend on the budget $\varepsilon$. Theorems~\ref{thm:main} and~\ref{thm:lower} characterize $\rho_k(\varepsilon)-1$ up to universal constant factors. Here we determine the leading constant in two regimes and give a sufficient budget for $\rho_k(\varepsilon)=H_k$. These are bounds on the optimal ratio for each budget, not additional guarantees for the single algorithm of Theorem~\ref{thm:main}. Throughout this section, $h_i$ denotes the original, unrounded prediction.

\begin{theorem}\label{thm:limits}
For each fixed $k\ge2$,
\[
 \lim_{\varepsilon\downarrow0}\frac{\rho_k(\varepsilon)-1}{\varepsilon}=1.
\]
If $\varepsilon\to\infty$ and $\varepsilon=o(k)$, then $\rho_k(\varepsilon)=2+o(1)$. For every $k\ge2$, $\rho_k(\varepsilon)=H_k$ whenever $\varepsilon\ge(3k^2+k)/2$.
\end{theorem}

For the last assertion, set $m=k$ in Lemma~\ref{lem:batches}. Its error bound is at most $\ell(3k^2-k-2)/2$, hence at most the stated budget times $\OPT$. Letting $\ell$ grow makes the expected ratio tend to $H_k$. The matching upper bound follows from Theorem~\ref{thm:main}. We prove the two limits next.

\subsection{Vanishing Error at Fixed Cache Size}

For the upper bound, draw $\theta$ uniformly from $(0,1)$ once and run the corrector alone, replacing each prediction $h_i$ by $\lfloor h_i+\theta\rfloor$. Since $y_i$ is an integer, the rounded prediction differs from $y_i$ with probability $\min\{1,e_i\}$. Lemma~\ref{lem:small} applies to any fixed integer predictions. Counting all mismatched indices, whether or not they are evicted, and then averaging over $\theta$ gives $\E\,\ALG_{\mathrm{corrector}}-\OPT\le\sum_i\min\{1,e_i\}\le\eta$. Thus $\rho_k(\varepsilon)\le1+\varepsilon$.

For a lower bound, request $m>k$ distinct pages and then repeat a uniformly chosen one of the first $m-1$. Predict $n+1$ throughout. The previous request to the returning page accounts for the only error, a prediction one step late. This late prediction is used only to establish the leading constant here. The proof of Theorem~\ref{thm:lower} uses only early or exact predictions.

Offline can keep the returning page and pays $m$. After the first $m$ requests the online cache holds the last page, leaving room for at most $k-1$ candidates. All predictions seen so far are identical, so
\[
 \rho_k(1/m)-1\ge\frac1m\left(1-\frac{k-1}{m-1}\right).
\]
For fixed $k$ take $m=\lceil1/\varepsilon\rceil$. Since $1/m\le \varepsilon$ and $m\varepsilon\to1$ as $\varepsilon\downarrow0$, monotonicity of $\rho_k$ proves the first limit in Theorem~\ref{thm:limits}.

\subsection{Growing Error Below the Cache Size}

Suppose $\varepsilon\to\infty$ and $\varepsilon=o(k)$. In Lemma~\ref{lem:hide} take $b=\ell$ and $m=\lfloor\sqrt{\varepsilon/2}\rfloor$. Eventually $2\le m\le k$ and the error is at most $\varepsilon \ell$. Letting $\ell$ grow gives $\rho_k(\varepsilon)\ge2-1/m=2-o(1)$.

For the matching upper bound, set $\lambda=k/8$ and modify the corrector as follows. On a full-cache miss, evict a resident with $h_v<t-\lambda$ if one exists; otherwise, evict a resident with maximum prediction. Let $B=\#\{i:e_i\ge\lambda\}$. We prove that this policy incurs at most $2\OPT+O(B)$ misses. The inequality $B\le8\eta/k$ will then give $\rho_k(\varepsilon)\le2+O(\varepsilon/k)$.

\paragraph{Counting irregular evictions.}
First consider times $t\le n-4\lambda$. Call an eviction \emph{regular} if its victim $v$ satisfies both $e_v<\lambda$ and $h_v>t+3\lambda$. At a regular eviction, the rule and the accuracy of $h_v$ imply that every resident $z$ satisfies
\begin{equation}\label{eq:regular}
 t-\lambda\le h_z\le h_v<y_v+\lambda,\qquad y_v>t+2\lambda.
\end{equation}
There are at most $B$ evictions with $e_v\ge\lambda$, because each request index is evicted at most once. This accounts for every eviction with $h_v<t-\lambda$. At any remaining irregular eviction, all $k$ resident predictions lie in $[t-\lambda,t+3\lambda]$. At most $4\lambda=k/2$ residents can return by $t+4\lambda\le n$, so at least $k/2$ of these predictions have error at least $\lambda$. On the other hand, a fixed prediction belongs to this interval for at most $4\lambda+1$ integer values of $t$. Counting the incidences between inaccurate predictions and irregular evictions bounds the number of these evictions by $B(4\lambda+1)/(k/2)=O(B)$.

\paragraph{Paying for regular evictions.}
We use the same pairing update as in Section~\ref{sec:small}, now comparing with Belady's schedule. Assign value zero to a self-pair and assign each other pair $(w,z)$ the value
\[
 c(w,z)=\ind_{\{h_z\ge y_w-\lambda\}}+\ind_{\{h_z>y_w+\lambda\}}.
\]
Let $\Phi$ be the sum of the pair values. We will bound our miss indicator plus $\Delta\Phi$ by twice Belady's miss indicator, allowing three additional units for each irregular eviction. A joint hit leaves the potential unchanged. Every other update creates at most one new contributing pair, so the inequality already holds when our policy hits and when it makes an irregular eviction.

Consider a regular eviction. If $w\ne v$, replacing $(u,z),(w,v)$ by $(w,z)$ cannot increase the value associated with $(w,v)$, because $h_z\le h_v$. If the update instead breaks a self-pair $(v,v)$, the increase is at most $\ind_{\{h_z>t+\lambda\}}$: equation~\eqref{eq:regular} gives $h_z<y_v+\lambda$ and $y_v-\lambda>t+\lambda$. This proves the required inequality on a joint miss. If Belady hits, then $y_u=t$ and $h_z\ge t-\lambda$. Deleting $(u,z)$ releases $1+\ind_{\{h_z>t+\lambda\}}$, which pays for our miss and any new potential contribution. The same charge covers the case $z=v$, when the update simply deletes $(u,v)$.

The potential is zero at the first fill. Sum the preceding inequality through time $\lfloor n-4\lambda\rfloor$ and allow one miss on each remaining request. The resulting total is at most
\[
 k+2(\OPT-k)+O(B)+\lceil k/2\rceil\le2\OPT+O(B).
\]
If the cache first fills in the last $\lceil k/2\rceil$ requests, the initial $k$ misses and this final allowance already suffice. If it never fills, both costs coincide. This proves the second limit in Theorem~\ref{thm:limits}.

\section{Power Losses}\label{sec:powers}

The same analysis also applies when prediction errors are measured by a power loss. For $p>0$, define $\eta_p=\sum_i e_i^p$, without taking a root, and let $\rho_{k,p}(\varepsilon)$ be the optimal ratio over inputs with $\eta_p\le\varepsilon\,\OPT$. The case $p=2$ is the squared-error loss considered by \citet[Section~3.3]{LV}.

\begin{theorem}\label{thm:p}
For every fixed $p>0$, uniformly over $k\ge2$ and $\varepsilon\ge0$,
\[
 \rho_{k,p}(\varepsilon)-1=\Theta_p\!\left(
  \min\{\varepsilon,\,1+\ln(1+\varepsilon/k^p),\,\ln k\}\right).
\]
Only the implicit constants may depend on $p$. The same algorithm works for all $p$ and $\varepsilon$, retaining 1-consistency and $H_k$-robustness.
\end{theorem}

\begin{proof}
For the upper bound, the error counts in Lemma~\ref{lem:upper} satisfy $W\le2^p\eta_p$ and $N\le(2/k)^p\eta_p$. Substituting these estimates gives the claimed dependence on $\varepsilon/k^p$. The estimate through $W$ remains valid for $0<p<1$, and the consistency and robustness guarantees are unchanged.

The lower bound is trivial for $\varepsilon=0$. For $\varepsilon>0$ and sufficiently large $\ell$, take $m=2$ in Lemma~\ref{lem:hide}. The loss per random round is at most $2^p$. Taking $b=\min\{\ell,\lfloor \varepsilon(k+\ell)/2^p\rfloor\}$ and letting $\ell$ grow gives
\[
 \rho_{k,p}(\varepsilon)-1\ge\min\{\varepsilon/2^{p+1},1/2\}.
\]

For the logarithmic lower bound, use Lemma~\ref{lem:batches} with $2\le m\le k$ and group candidates by the number of passes they wait through. Number the revealing passes from $i=0$. At most $m/2^i$ candidates remain unrevealed before pass $i$, and a candidate revealed there has error at most $(i+3)k$. Include the omitted candidate in the last revealing batch; the same allowance covers the final repeated pass and its return in the next round. Thus the power loss per round is at most
\[
 \sum_{i\ge0}\frac{m}{2^i}\bigl((i+3)k\bigr)^p
 =C_p m k^p,\qquad C_p=\sum_{i\ge0}\frac{(i+3)^p}{2^i}<\infty.
\]
The cost bound remains $k+\ell H_m$, while $\OPT=k+\ell$. Letting $\ell$ grow therefore gives
\[
 \rho_{k,p}(C_p m k^p)\ge H_m.
\]
For $\varepsilon\ge2C_p k^p$, choose
\[
 m=\min\left\{k,\left\lfloor\frac{\varepsilon}{C_p k^p}\right\rfloor\right\}.
\]
Then $C_p m k^p\le\varepsilon$, and $H_m-1$ gives the logarithmic term, capped at order $\ln k$. Combining it with the small-error bound covers all $\varepsilon\ge0$ and proves the theorem.

\end{proof}

\section{Discussion}\label{sec:discussion}

Two questions remain. Section~\ref{sec:limits} identifies sharp constants in two regimes: for fixed $k$, the optimal excess ratio is asymptotic to $\varepsilon$ as $\varepsilon\downarrow0$, while the optimal ratio tends to two when $\varepsilon\to\infty$ and $\varepsilon=o(k)$. It is open whether one algorithm can attain both limits without knowing the budget and still retain $H_k$-robustness.

The second question is computational. RPB-OM processes each request in $O(\log k)$ time \citep{Chen}. Achieving all three guarantees in $O(\log k)$ time per request remains a separate goal.

\section*{AI Disclosure Statement}
\addcontentsline{toc}{section}{AI Disclosure Statement}

Generative AI assisted in drafting the manuscript and developing the proofs. The main ideas originated with the authors, who also contributed to simplifying the proofs and proofreading the manuscript.

\end{document}